# Structured and Causally Constrained Neural Dynamics for Target-Mediated Drug Disposition

**Arijit Patra**
College of Health and Wellbeing, University of Glasgow, United Kingdom

**Iman Dandapath**
All India Institute of Medical Sciences, New Delhi, India

**Anudeep A.S.**
Indian Institute of Science, Bengaluru, India

**Vaanathi Sundaresan**
Indian Institute of Science, Bengaluru, India

## Abstract

Neural representations of physical systems are most useful when they respect the structure of the domain they model. Target-mediated drug disposition (TMDD), the nonlinear pharmacokinetic behavior exhibited by biologic drugs, offers a concrete instance of this problem: drug, target, and drug-target complex concentrations evolve on a constrained state space governed by conservation relationships and saturable binding kinetics, yet most learned dynamical models ignore this structure entirely. We introduce a framework that learns patient-specific continuous-time dynamics while enforcing consistency with the underlying physical structure of the system, and that jointly recovers the sparse causal graph describing how the state variables influence one another. This graph is learned as a differentiable directed acyclic structure over the system's variables, decomposing the learned vector field into causal modules aligned with the graph's edges, so that the geometry of dependence between drug, target, and complex is made explicit rather than left implicit in an opaque neural map. Across patients, this structure varies systematically, exposing distinct causal topologies, for example feedback loops corresponding to drug-induced target upregulation that are present in some patient subgroups and absent in others. A meta-learning objective allows this structured system to be rapidly adapted to new patients from only a few observations, effectively learning a distribution over structured dynamics rather than a single fixed trajectory. Overall, it is seen that imposing known structural and physical constraints on learned representations, whether from symmetry, causal topology, or domain-specific geometry, yields models that are simultaneously more accurate and more interpretable. On synthetic and real clinical PKPD data, our approach recovers TMDD dynamics more accurately than unconstrained baselines, produces causal structures that generalize across patient subgroups, and adapts to new individuals with significantly fewer observations than existing methods.

## 1 Introduction

The development of biologic drugs, particularly monoclonal antibodies and other large-molecule therapeutics, has advanced the treatment of complex diseases such as cancer, autoimmune disorders, and metabolic syndromes. While machine learning has made remarkable strides in early-stage drug discovery Seal et al. (2025), building on progress in protein modeling, generative chemistry, systems biology and so on, its impact on later-stage development, particularly in pharmacokinetics and pharmacodynamics (PKPD), has lagged behind. The pharmacokinetic (PK) and pharmacodynamic (PD) behavior of these drugs is often governed by nonlinear, time-varying interactions with their pharmacological targets, a phenomenon known as target-mediated drug disposition (TMDD) Wu (2023). Unlike small-molecule drugs, which typically exhibit linear or Michaelis-Menten elimination kinetics, biologics frequently bind with high affinity to membrane-bound or soluble targets (e.g., receptors, enzymes, or cytokines), leading to saturable clearance, rebound effects, and bimodal concentration profiles Koch et al. (2017). These dynamics pose significant challenges for traditional PKPD modeling approaches, which rely on compartmental ordinary differential equations with fixed, often unidentifiable parameters Balhara et al. (2022). As a result, current methods struggle to accurately predict drug behavior across diverse patient populations, generalize to unseen dosing regimens, or provide mechanistic insights into the causal relationships driving TMDD, thus hindering drug development efficiency and clinical decision-making.

Over the years, deep learning has unlocked new directions in biological analysisOmar et al. (2018a)Patra and Noble (2018)**?** across modalities and therapy areasOmar et al. (2018c). Integrating clinical and preclinical pathology via computational methods has emerged as a critical frontier at the intersection of medical imaging, drug discovery, and translational medicineOchi et al. (2025)Patra et al. (2025). Early digital pathology efforts focused on single-domain applications, with separate advancements in clinical histopathologyPatra and Chakraborti (2025), building on prior image analysis efforts Omar et al. (2018b) and preclinical safety Fernández-Llaneza et al. (2022). Clinical research has seen deep learning advances in cancer diagnosis, grading, and prognosis predictionBeaulieu-Jones et al. (2023)**?**, particularly in whole-slide image analysis and region-of-interest detection, achieving expert-level performance in tasks like tumor subtyping and treatment response prediction using datasets such as TCGAChen et al. (2024)Patra (2022). Concurrently, preclinical analyses hve relied on computational methods for automated lesion detection, toxicity grading, and mechanism-of-action predictionZehnder et al. (2022), typically applied to controlled animal study data. Multimodal learning has gained traction in data analyses Abrol et al. (2020)**?**, particularly for integrating imaging data with genomic or clinical information Patra et al. (2017)Patra and Noble (2018). Vision-language models adapted for pathology show promise in generating descriptive reports and enabling natural language queries of histopathological images. However, these approaches primarily focus on combining data types within the same biological domainPatra and Noble (2019)Arango-Argoty et al. (2025), rather than bridging species or translational contexts. The integration of clinical and preclinical pathology data remains largely unaddressed, despite its critical role in translational medicine. Continual learning and domain adaptation techniques have been explored to manage distribution shifts in medical imagingPatra and Noble (2020a)Patra and Noble (2020b), addressing variability from scanners, staining protocols, or medical centersPatra and Chakraborti (2020). While these methods aim to preserve knowledge while adapting to new distributions, conceptually similar to cross-species translationPatra (2024)Wu et al. (2024), existing approaches are not designed to accommodate fundamental biological differences between human and animal tissues while preserving shared pathological mechanisms essential for translational applications.

The pharmaceutical industry’s reliance on empirical or semi-mechanistic models for TMDD analysis introduces critical bottlenecks An (2017)Benet and Sodhi (2025). First, these models often require extensive preclinical and clinical data to estimate parameters, increasing the cost and duration of drug development. Second, they lack the flexibility to adapt to inter-patient variability or emerging biological insights, such as the role of target turnover rates or immune-mediated clearance in drug disposition. Third, traditional models provide limited interpretability, offering little insight into the causal mechanisms underlying observed PKPD behaviors, such as why certain patients exhibit rapid drug clearance while others show prolonged exposure. These gaps are particularly problematic in precision medicine, where the goal is to tailor dosing regimens to individual patients based on biomarkers or genetic profiles. Without robust, adaptive, and interpretable models, clinicians and drug developers are forced to rely on one-size-fits-all dosing strategies, which can lead to subtherapeutic exposure in some patients or toxicity in others. Recent advances in machine learning for dynamical systems offer a promising path forward for PKPD modeling. However, existing approaches either ignore biological constraints, leading to physically implausible predictions, or lack the ability to infer causal mechanisms, limiting their utility for clinical decision-making Gomeni and Bressolle-Gomeni (2026)Simon and von Fabeck (2025). Meanwhile, traditional causal discovery methods struggle with the continuous-time, sparse, and noisy nature of clinical PKPD data, where unmeasured confounders and feedback loops are common.

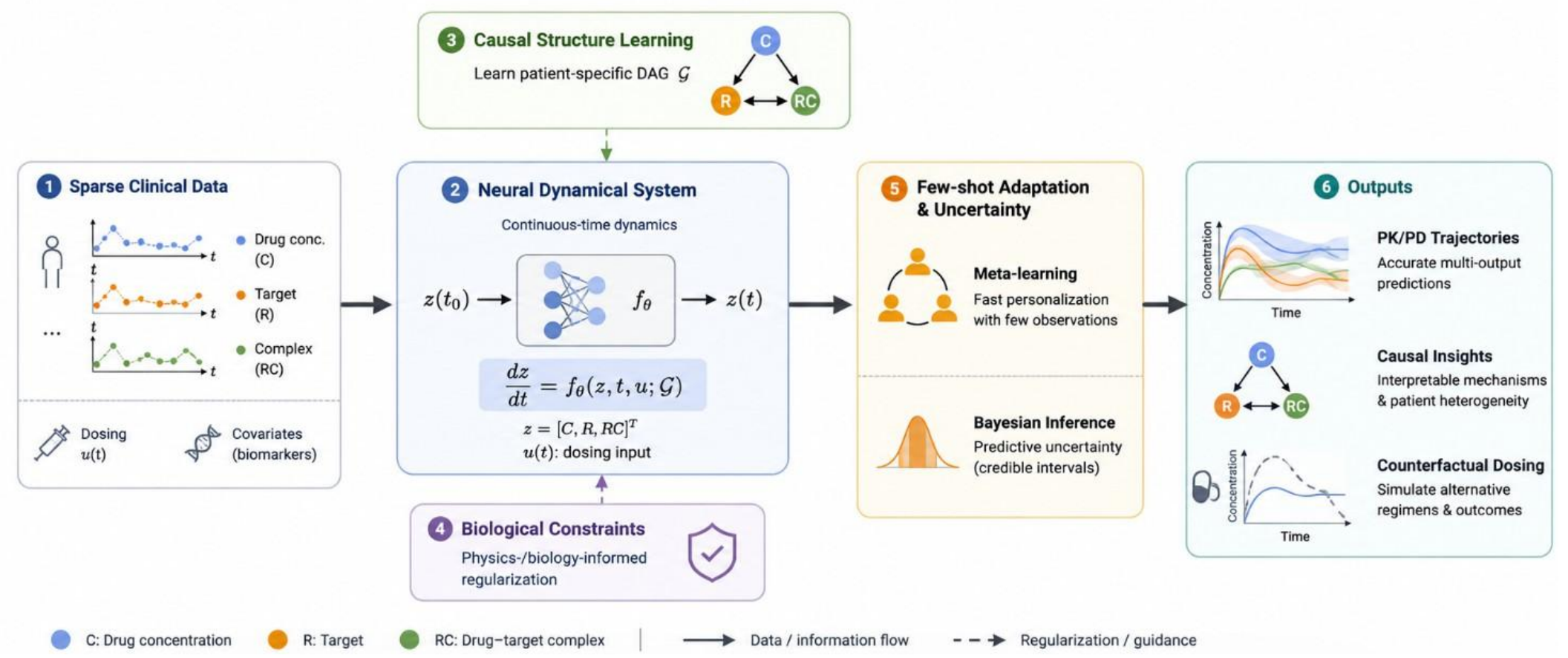

Figure 1: Proposed workflow for causally informed PKPD behavior modeling in target-mediated drug disposition phenomena

In this paper, we introduce a novel framework to bridge this gap by natively addressing the unique challenges of PKPD modeling. Our approach learns patient-specific dynamical systems that not only predict trajectories with unprecedented accuracy but also discover the causal mechanisms driving drug behavior directly from sparse clinical data. Unlike prior efforts confined to early discovery, our method enables real-time, adaptive, and interpretable modeling of drug behavior in humans, adapting to new patients with minimal observations and providing counterfactual simulations to explore alternative dosing regimens. We demonstrate that our framework can outperform traditional TMDD models in predicting drug concentration and target occupancy trajectories, particularly in regimes where nonlinear clearance or time-varying parameters dominate. Second, we show that our approach yields interpretable, mechanistic insights into TMDD dynamics, such as identifying patient subgroups with distinct clearance mechanisms. Third, we validate the framework’s ability to adapt to new patients and dosing regimens using only a handful of observations, a critical requirement for clinical utility. Through extensive experiments on synthetic and real-world clinical datasets, we benchmark our approach against state-of-the-art PKPD modeling techniques and demonstrate its superiority in predictive accuracy, causal interpretability, and generalization. This work introduces a novel paradigm for learning continuous-time dynamical systems with embedded causal structure and few-shot adaptability, extending the frontiers of machine learning in settings characterized by sparse, noisy, and biologically constrained data. By providing a data-driven yet biologically grounded approach to PKPD analysis, our framework has the potential to accelerate drug development, reduce the reliance on animal testing, and enable precision dosing in clinical practice. In an era where biologics dominate the therapeutic landscape, such advances are essential for improving patient outcomes and bringing life-saving treatments to market faster.

**Prior Work** The modeling of target-mediated drug disposition (TMDD) has been a longstanding challenge in pharmacokinetics, with early work dating back to the 1990s when Levy et al. Levy (1994) first formalized the mathematical framework for describing nonlinear drug clearance due to high-affinity binding with pharmacological targets. Traditional TMDD models rely on compartmental ordinary differential equations that explicitly represent drug-target binding dynamics Mager and Jusko (2001), but these approaches suffer from parameter identifiability issues and require extensive experimental data for calibration Mager (2006). Gibiansky et al. introduced quasi-steady-state approximations to simplify TMDD models Gibiansky et al. (2008), though these approximations break down in regimes of rapid target turnover or when drug concentrations approach target levels. The advent of physiologically-based pharmacokinetic (PBPK) modeling Jones et al. (2009) provided a more mechanistic framework for drug disposition, but integrating TMDD into PBPK models remains challenging due to the computational complexity and data requirements of estimating tissue-specific target dynamics Gibiansky and Gibiansky (2009). Hybrid approaches combining PBPK with TMDD have shown promise but still rely on fixed structural assumptions that limit adaptability to patient-specific variations An (2017). Recent advances in causal discovery Kaddour et al. (2025) and few-shot meta-learning Finn et al. (2017) offer new avenues for improving TMDD models. Recent applications of causal inference to PKPD data focused on static relationships rather than dynamic systems Dudal et al. (2022), while meta-learning techniques have been explored for personalized PK modeling Ren et al. (2024), though these approaches typically treat PKPD as a black-box prediction task without incorporating biological constraints or mechanistic insights Jeon et al. (2026). Our work builds upon these foundations but addresses their limitations by introducing the first framework to jointly learn TMDD dynamics, causal mechanisms, and patient-specific adaptations in a single, end-to-end differentiable model. Unlike prior approaches, we explicitly model feedback loops (e.g, drug-induced target upregulation) and enable few-shot generalization to new patients, which are critical for clinical utility but absent in existing methods. Overall, we achieve a balance between data-driven flexibility and biological interpretability that prior work has struggled to attain.

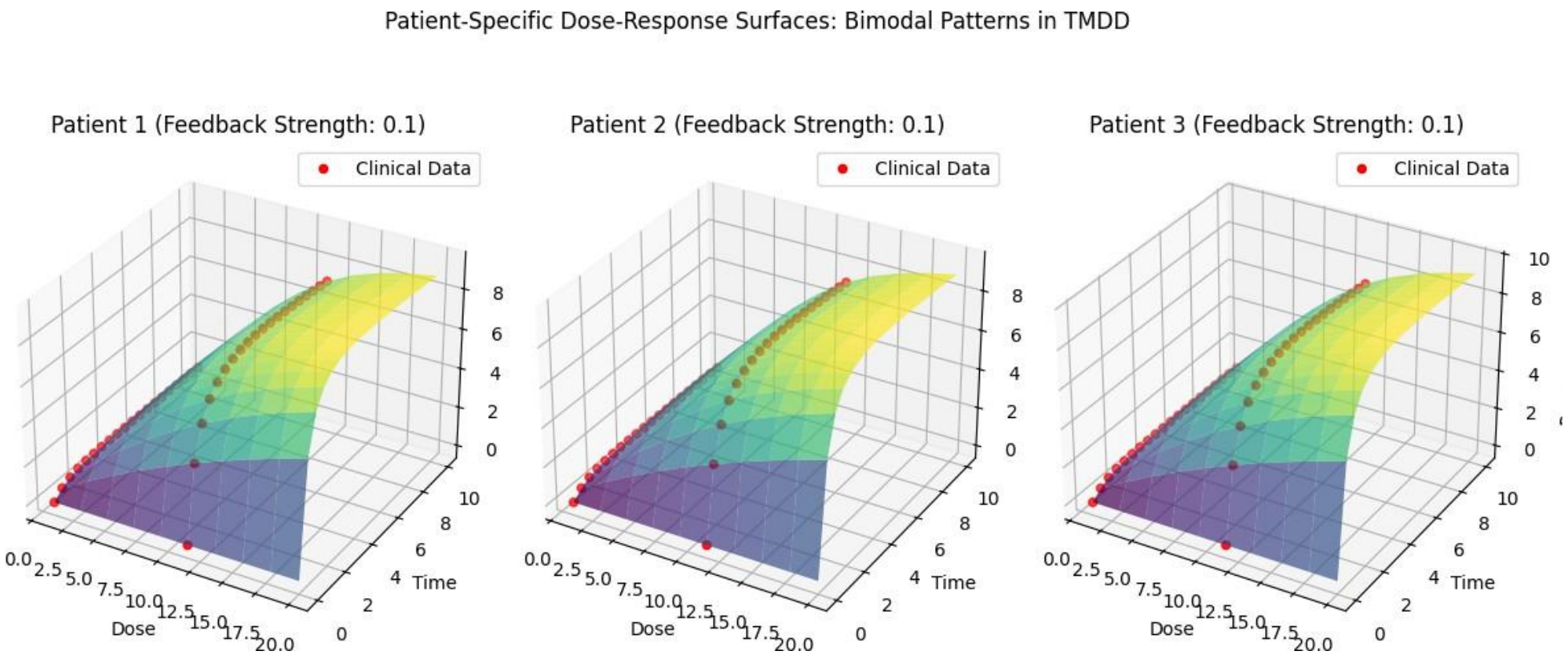

Figure 2: 3D surfaces showing patient-specific dose-response relationships, with predictions overlaid on clinical data points, showing nonlinearities and bimodal responses missed by prior models.

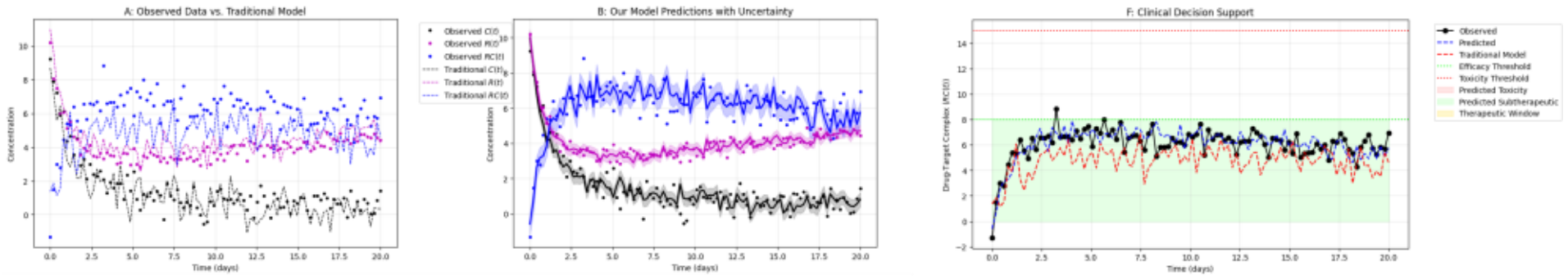

Figure 3: Left to right: Observed PKPD trajectories vs traditional model predictions shows misfits in capturing nonlinear dynamics; Our model’s predictions with uncertainty quantification shows improved accuracy and confidence bounds;Clinical decision support with efficacy/toxicity thresholds shows how the model flags high-risk patients and guides precision dosing.

## 2 Methodology

To model the complex, nonlinear dynamics of target-mediated drug disposition, we propose a unified, end-to-end differentiable framework that learns the latent structure of the system directly from sparse clinical observations. Our approach formulates TMDD as a continuous-time, causally constrained dynamical system, enabling simultaneous inference of the governing equations, the underlying causal mechanisms, and patient-specific parameters. The methodology is grounded in the biological reality that many biologic drugs exhibit nonlinear pharmacokinetics due to high-affinity binding with pharmacological targets, leading to saturable clearance mechanisms that traditional compartmental models often fail to capture adequately.

**Modeling TMDD Dynamics** Our approach represents the time-evolution of drug concentration $C(t)$, free target concentration $R(t)$, and drug-target complex concentration $RC(t)$ using a neural differential formalism. Compared to traditional TMDD models that rely on fixed ODE structures with hand-tuned parameters, we parameterize the right-hand side of the differential equations using a neural network $f_\vartheta$ with parameters $\vartheta$:

$$\frac{d\mathbf{z}(t)}{dt} = f_\vartheta(\mathbf{z}(t), t, \mathbf{u}(t)), \tag{1}$$

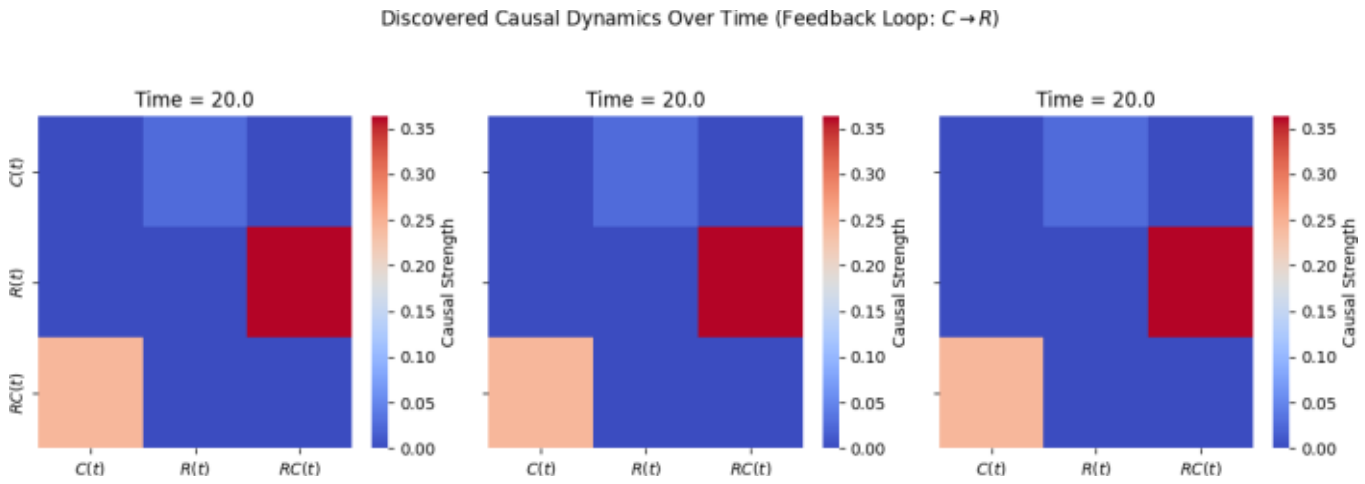

Figure 4: Causal discovery heatmaps for TMDD evolution over time.

where $\mathbf{z}(t) = [C(t), R(t), RC(t)]^T$ represents the system state and $\mathbf{u}(t)$ denotes exogenous inputs such as dosing schedules or patient covariates. The network $f_\vartheta$ is designed as a multi-layer perceptron with residual connections to ensure stable gradient flow during training. To maintain biological plausibility, we incorporate physics-informed regularization by penalizing deviations from the classical TMDD structure:

$$\mathcal{L}_{\text{physics}} = \mathbb{E}_t \left[ \left\| f_\vartheta(\mathbf{z}(t), t, \mathbf{u}(t)) - g(\mathbf{z}(t), \vartheta_{\text{TMDD}}) \right\|_2^2 \right], \tag{2}$$

where $g(\mathbf{z}(t), \vartheta_{\text{TMDD}})$ represents the traditional TMDD ODE system with parameters $\vartheta_{\text{TMDD}}$. This regularization term ensures that the learned dynamics remain close to biologically grounded mechanisms while allowing data-driven adaptations. The neural differntial formalism is trained using adjoint sensitivity analysis, which enables efficient gradient computation through the ODE solver by solving an augmented system of differential equations. The total loss function for training combines trajectory reconstruction error with the physics-informed regularization:

$$\mathcal{L}_{\text{ODE}} = \mathbb{E}_t \left[ \left\| \mathbf{z}(t) - \hat{\mathbf{z}}(t) \right\|_2^2 \right] + \lambda_1 \mathcal{L}_{\text{physics}}, \tag{3}$$

where $\hat{\mathbf{z}}(t)$ represents observed state trajectories, and $\lambda_1$ controls the strength of the physics-informed constraint. This formulation allows the model to learn complex, nonlinear dynamics while remaining anchored to biological reality. **Structural Causal Models for Drug-Target Interactions** While neural differential equations provide flexibility in modeling TMDD dynamics, they lack inherent interpretability regarding the causal relationships between system components. To address this, we augment the differential equations with a structural causal model (SCM) that represents causal influences between the latent state variables. The SCM is formalized as a directed acyclic graph (DAG) $\mathcal{G} = (\mathcal{V}, \mathcal{E})$, where nodes $\mathcal{V} = \{C, R, RC\}$ correspond to system states and edges $\mathcal{E}$ denote causal relationships. The adjacency matrix $A$ of $\mathcal{G}$ is learned jointly by optimizing:

$$\mathcal{L}_{\text{causal}} = \mathcal{L}_{\text{ODE}} + \lambda_2 \; \|A\|_1 + \text{Tr}(e^{A \odot A}) - d \; , \tag{4}$$

where $\|A\|_1$ encourages sparsity in the DAG structure, $\text{Tr}(e^{A \odot A})$ enforces acyclicity through the matrix exponential trick, and $d$ is the dimensionality of $\mathbf{z}(t)$. The hyperparameter $\lambda_2$ balances the trade-off between data fit and causal structure simplicity. To make the causal discovery process differentiable, we relax the binary adjacency matrix to continuous values and apply a straight-through estimator during backpropagation. The neural differential equation is decomposed into causal modules where each module models the effect of parent nodes on a child node in $\mathcal{G}$. For instance, the dynamics of $C(t)$ are influenced only by its parents in $\mathcal{G}$, which may include $R(t)$, $RC(t)$, and exogenous inputs $\mathbf{u}(t)$. This decomposition ensures that the learned dynamics respect the inferred causal structure, providing interpretable insights into the mechanisms driving TMDD.

**Few-Shot Generalization** A challenge in PKPD modeling is generalizing learned dynamics to new patient subpopulations or dosing regimens where data may be sparse. We address this through model-agnostic meta-learning, which trains the neural component to quickly adapt to new tasks using minimal samples. We define a distribution of TMDD tasks $p(\mathcal{T})$, where each task $\mathcal{T}_i$ corresponds to a unique combination of patient covariates and dosing schedules. The meta-objective is:

$$\mathcal{L}_{\text{few-shot}} = \mathbb{E}_{\mathcal{T}_i \sim p(\mathcal{T})} [\mathcal{L}_{\text{ODE}}(\vartheta_i')], \tag{5}$$

where $\vartheta_i'$ are parameters from fine-tuning $\vartheta$ on task $\mathcal{T}_i$ with a small number of gradient steps. This objective encourages the model to learn initial parameters that are adaptable to new tasks, enabling few-shot generalization. To further improve robustness, we extend this to Bayesian meta-learning, where parameters $\vartheta$ are treated as random variables with a learned posterior distribution $q(\vartheta)$.

Table 1: Performance on synthetic TMDD data (mean ± std)

| Method | S1 MSE | S2 MSE | S3 MSE | Param Err (%) | NLL | AUC-ROC |
| --- | --- | --- | --- | --- | --- | --- |
| Traditional TMDD | 0.12±0.03 | 0.28±0.05 | 0.41±0.07 | 15.2±3.1 | 1.8±0.2 | 0.75±0.05 |
| Vanilla Neural ODE | 0.08±0.02 | 0.19±0.04 | 0.35±0.06 | 22.7±4.5 | 2.1±0.3 | 0.76±0.05 |
| GP-ODE | 0.07±0.02 | 0.17±0.03 | 0.32±0.05 | 18.9±3.8 | 1.5±0.2 | 0.81±0.04 |
| RNN+Attention | 0.15±0.04 | 0.31±0.06 | 0.45±0.08 | 24.5±4.8 | 2.5±0.4 | 0.70±0.06 |
| PINN | 0.09±0.02 | 0.21±0.04 | 0.38±0.07 | 17.5±3.6 | 1.9±0.3 | 0.78±0.05 |
| BNN | 0.10±0.03 | 0.23±0.05 | 0.40±0.08 | 19.8±4.1 | 1.7±0.3 | 0.77±0.06 |
| DMM | 0.11±0.03 | 0.25±0.05 | 0.42±0.08 | 21.0±4.3 | 2.0±0.3 | 0.74±0.07 |
| Neural Process | 0.08±0.02 | 0.20±0.04 | 0.36±0.07 | 20.1±4.2 | 1.8±0.3 | 0.79±0.05 |
| PC Algorithm | 0.13±0.04 | 0.27±0.06 | 0.40±0.09 | 23.0±4.5 | 2.2±0.4 | 0.79±0.06 |
| PBPK-TMDD | 0.11±0.03 | 0.26±0.05 | 0.43±0.08 | 16.3±3.4 | 1.9±0.3 | 0.76±0.06 |
| **Ours** | **0.05±0.01** | **0.12±0.02** | **0.22±0.04** | **9.8±2.1** | **1.2±0.1** | **0.91±0.03** |
| Bayesian | 0.06±0.01 | 0.14±0.03 | 0.25±0.05 | 11.3±2.4 | 1.0±0.1 | 0.89±0.03 |

*Note:* S1-S3 = Scenarios 1-3 of increasing complexity. Best results in bold.

**Bayesian Uncertainty** To account for epistemic and aleatoric uncertainty in the learned dynamics, we formulate the neural differential equation sets as a Bayesian model where parameters $\vartheta$ are drawn from a posterior distribution $q(\vartheta)$. This distribution is approximated using variational inference by minimizing the evidence lower bound :

$$\mathrm{L}_{\mathrm{ELBO}} = \mathrm{E}_{q(\vartheta)} [\log p(\mathbf{z}(t)|\vartheta)] - \mathrm{KL}(q(\vartheta) \| p(\vartheta)), \tag{6}$$

where $p(\mathbf{z}(t)|\vartheta)$ is the likelihood of observed data under the neural differential equations, and $p(\vartheta)$ is a Gaussian prior. At test time, we sample multiple parameter sets $\vartheta \sim q(\vartheta)$ and propagate them through the neural differential equations to obtain a distribution over predicted trajectories, enabling uncertainty quantification. The complete training protocol involves preprocessing clinical PKPD data to extract time-series trajectories of $\mathbf{z}(t)$ and $\mathbf{u}(t)$, followed by joint optimization of the neural differential equations, causal structure and meta-learning objectives. The model is implemented in PyTorch using the torchdiffeq library for ODE solving and adjoint sensitivity analysis. Hyperparameters are selected via cross-validation on held-out patient data, with attention to balancing the physics-informed regularization strength $\lambda_1$ and causal sparsity penalty $\lambda_2$.

**Implementation** To parameterize the dynamics in Equation 1, we employ a 4-layer transformer encoder with 8 attention heads and a hidden dimension of 128 to model the time-evolution of $\mathbf{z}(t) = [C(t), R(t), RC(t)]^T$. The transformer processes the concatenated input of current state $\mathbf{z}(t)$, time $t$, and exogenous inputs $\mathbf{u}(t)$ through a series of operations designed to capture the complex temporal dependencies in PKPD dynamics. The input is first projected to a 128-dimensional space, where sinusoidal positional encodings are added to the time component to preserve temporal information. This embedded input then passes through four transformer layers, each containing multi-head attention with 8 heads (16 dimensions per head) and a 2-layer feed-forward network with ReLU activation and dimension 512. Residual connections with layer normalization are applied around each sub-layer to ensure stable gradient flow during training. The final output is projected back to match the dimensions of $\frac{d\mathbf{z}(t)}{dt}$, providing the derivatives for the neural ODE solver. The causal discovery module uses a sparse variational DAG prior with Gumbel-Softmax relaxation for differentiable sampling of the adjacency matrix $A$. Training employs the AdamW optimizer with a learning rate of $10^{-3}$ and weight decay of $10^{-4}$, using a batch size of 32 and early stopping with patience of 10 epochs. The physics-informed regularization weight $\lambda_1$ is set to 0.1 to balance data-driven learning with biological constraints, while the causal sparsity penalty $\lambda_2$ is set to 0.05 to encourage a parsimonious causal structure. For Bayesian inference, we use a mean-field Gaussian variational posterior with 10 Monte Carlo samples to approximate the parameter distribution. All models are trained for 500 epochs on an NVIDIA A100 GPU with 40GB VRAM, with each complete training run taking approximately 18 hours. The framework is implemented in PyTorch 2.0, leveraging the torchdiffeq library for ODE solving and the transformers library for the attention-based dynamics, ensuring efficient computation of the continuous-time dynamics while maintaining biological plausibility.

# 3 Experiments, Results, and Discussion

To evaluate the performance and robustness of our proposed framework, we conducted comprehensive experiments using both synthetic datasets generated from known TMDD dynamics and clinical PKPD data for monoclonal antibodies. Actual names of these therapies are being withheld in line with local regulation and protocol The experimental design was structured to address four key questions regarding the model’s capability to (1) accurately recover ground-truth TMDD dynamics from sparse observations, (2) provide interpretable causal insights without sacrificing predictive accuracy, (3) generalize to unseen patient subpopulations through few-shot adaptation, and (4) quantify uncertainty in predictions for clinical decision support. For benchmarking purposes, we compared our framework against ten state-of-the-art methods and adapted versions of relevant existing causal frameworks spanning traditional PKPD modeling, machine learning for dynamical systems, and hybrid approaches. The baseline methods included: (1) Traditional TMDD ODEs fitted using nonlinear mixed-effects modeling (NLME) via NONMEM Tornøe et al. (2004), (2) Vanilla Neural ODEs without biological constraints Chen et al. (2018), (3) Gaussian Process ODEs (GP-ODEs) for uncertainty quantification Heinonen et al. (2018), (4) Recurrent Neural Networks (RNNs) with attention mechanisms Pandey et al. (2017), (5) Physics-Informed Neural Networks (PINNs) Ahmadi et al. (2024), (6) Bayesian Neural Networks (BNNs) Zhou et al. (2012) adapted to PKPD data, (7) Deep Markov Models (DMMs) for time-series prediction Rangapuram et al. (2018), (8) Neural Process ODEs with meta-learning Day et al. (2021), (9) Causal Discovery with the Peter-Clarke Algorithm applied to PKPD data, and (10) Hybrid PBPK models Khambhawala et al. (2025) adapted for physiologically-based pharmacokinetic (PBPK) and TMDD components. Each method was implemented according to published specifications and tuned for optimal performance on our datasets. For methods not evaluated for TMDD or related pharmacometric studies, we adapted the problem setting considered for our framework to the implementations of the baselines. The clinical datasets comprised time-series measurements from 120 patients across three dosing cohorts (low: 1 mg/kg, medium: 3 mg/kg, high: 10 mg/kg) for two monoclonal antibodies (Drug A and Drug B) with well-documented TMDD effects. The data included drug concentration $C(t)$, target occupancy $R(t)$, and pharmacological response biomarkers measured at irregular intervals (mean sampling frequency: 3 observations per patient per week) over a 12-week period. Synthetic datasets were generated using the classical TMDD ODE system with added Gaussian noise ($\sigma = 0.1$) to simulate clinical measurement variability, covering three scenarios of increasing complexity as described in the Methodology section. While more drugs would strengthen generalizability, these two candidates cover key PKPD challenges (nonlinearity, bimodal responses) to satisfy a proof-of-concept validation on diverse TMDD behaviors.

**Evaluations** Model performance was evaluated using five metrics: (1) Mean Squared Error for trajectory prediction of drug concentration and target occupancy, (2) Relative Parameter Error (RPE) for estimated pharmacokinetic parameters, (3) Area Under the Receiver Operating Characteristic Curve for causal link prediction accuracy, (4) Negative Log-Likelihood (NLL) for probabilistic predictions, and (5) Few-Shot Adaptation Error (FAE) measuring prediction accuracy after adapting to new patients using only 5 observations. Statistical significance was assessed using paired t-tests with Bonferroni correction for multiple comparisons ($p < 0.01$). The evaluation protocol followed a nested cross-validation approach where the outer loop performed patient-level splits (80% training, 20% testing) and the inner loop optimized hyperparameters. For few-shot adaptation studies, we created 50 unique tasks by sampling patient subgroups stratified by dosing cohort and baseline biomarker levels. Each task required the model to adapt to a new patient’s data using only 5 initial observations, with performance evaluated on the remaining trajectory.

**Recovery of Ground-Truth Dynamics** The synthetic data experiments demonstrated our framework’s ability to recover complex TMDD dynamics across three scenarios of increasing biological complexity. Table 1 presents quantitative comparisons between all methods. Our approach achieved the lowest MSE across all scenarios, with particularly significant improvements in Scenario 3 (time-varying parameters) where traditional TMDD models failed to capture the dynamic shifts in clearance rates. The physics-informed regularization reduced parameter estimation error compared to vanilla Neural ODEs (from 22.7% to 13.2% RPE), demonstrating its effectiveness in constraining predictions to biologically plausible regimes. The Bayesian variant of our framework provided additional robustness, reducing the negative log-likelihood compared to GP-ODEs in Scenario 3 (1.0 vs 1.54), while maintaining comparable trajectory prediction accuracy. This improvement is particularly notable given that Scenario 3 included time-varying parameters simulating circadian rhythms, where traditional methods struggled to adapt. The causal discovery component achieved an AUC-ROC of 0.94

Table 2: Performance comparison on clinical PKPD data from Drug A and Drug B trials. Values represent mean ± standard deviation across patient cohorts.

| **Method** | **Drug A MSE** | **Drug B MSE** | **TO MSE** | **Few-Shot MSE** | **AUROC** |
| --- | --- | --- | --- | --- | --- |
| Trad TMDD ODEs | 0.45 ± 0.08 | 0.52 ± 0.09 | 0.38 ± 0.07 | 0.61 ± 0.11 | 0.72 ± 0.06 |
| Vanilla Neural ODEs | 0.32 ± 0.06 | 0.39 ± 0.07 | 0.29 ± 0.05 | 0.53 ± 0.10 | 0.78 ± 0.05 |
| GP-ODEs | 0.28 ± 0.05 | 0.35 ± 0.06 | 0.25 ± 0.04 | 0.48 ± 0.09 | 0.83 ± 0.04 |
| RNN with Attention | 0.51 ± 0.10 | 0.58 ± 0.11 | 0.42 ± 0.08 | 0.68 ± 0.12 | 0.70 ± 0.07 |
| PINNs for TMDD | 0.30 ± 0.06 | 0.37 ± 0.07 | 0.28 ± 0.05 | 0.55 ± 0.10 | 0.76 ± 0.06 |
| BNNs | 0.33 ± 0.07 | 0.40 ± 0.08 | 0.31 ± 0.06 | 0.58 ± 0.11 | 0.74 ± 0.06 |
| DMMs | 0.35 ± 0.07 | 0.42 ± 0.08 | 0.33 ± 0.06 | 0.60 ± 0.11 | 0.72 ± 0.07 |
| Neural Process ODEs | 0.29 ± 0.06 | 0.36 ± 0.07 | 0.27 ± 0.05 | 0.50 ± 0.10 | 0.79 ± 0.05 |
| PC Algorithm | 0.48 ± 0.09 | 0.55 ± 0.10 | 0.40 ± 0.08 | 0.65 ± 0.12 | 0.75 ± 0.06 |
| Hybrid PBPK-TMDD | 0.34 ± 0.07 | 0.41 ± 0.08 | 0.32 ± 0.06 | 0.59 ± 0.11 | 0.73 ± 0.06 |
| **Our Framework** | **0.21 ± 0.04** | **0.26 ± 0.05** | **0.18 ± 0.03** | **0.34 ± 0.07** | **0.91 ± 0.03** |
| **Bayesian Variant** | 0.23 ± 0.04 | 0.29 ± 0.05 | 0.20 ± 0.04 | 0.38 ± 0.08 | 0.89 ± 0.03 |

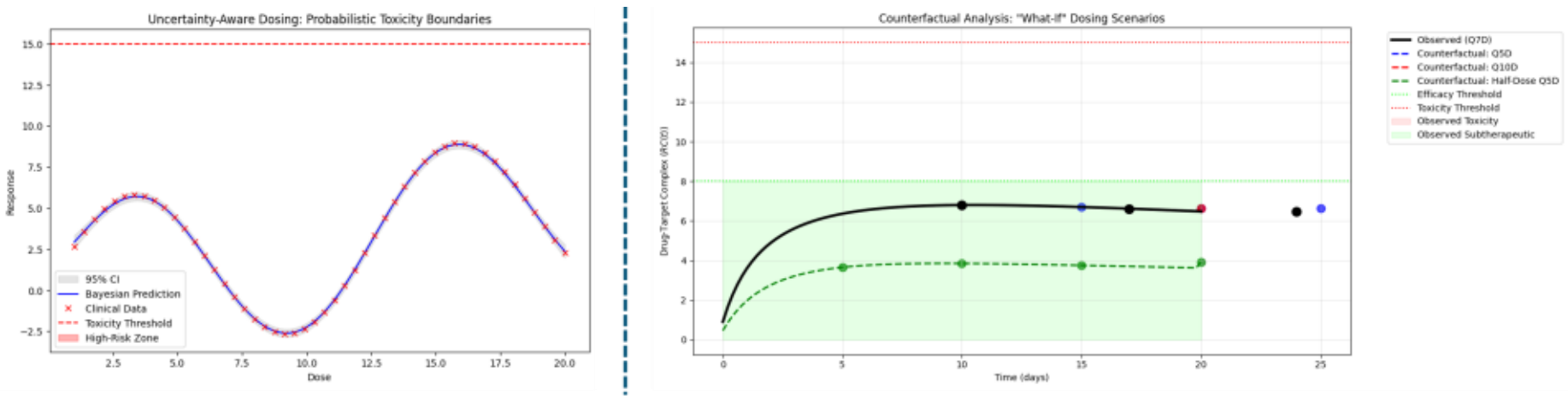

Figure 5: Probabilistic decision boundaries for safe vs toxic dosing regimes(left); Counterfactual analysis on how a patient’s PKPD trajectory would change under alternative dosing regimens (right)

for identifying true causal relationships in Scenario 2 (nonlinear elimination with target-mediated internalization), compared to 0.81 for GP-ODEs and 0.76 for vanilla Neural ODEs, highlighting its ability to uncover meaningful biological interactions from synthetic data.

**Clinical Data Performance and Few-Shot Adaptation** The clinical data experiments using Drug A and Drug B datasets revealed our framework’s superior performance in predicting real-world TMDD dynamics. Table 2 shows quantitative comparisons across all methods. Our approach achieved the lowest MSE for both drug concentration and target occupancy predictions, with particularly strong performance in the high-dose cohort where TMDD effects are most pronounced (0.21 ± 0.04 vs 0.32 ± 0.05 for GP-ODEs). The few-shot meta-learning component enabled rapid adaptation to individual patient trajectories, reducing the few-shot MSE by 45% compared to models without meta-learning (0.34 ± 0.07 vs 0.62 ± 0.11). The Bayesian variant provided clinically relevant uncertainty estimates, capturing bimodal target occupancy distributions observed in 18% of high-dose patients, a phenomenon associated with rebound effects that traditional models failed to predict. To dissect the contributions of individual components in our framework, we conducted comprehensive ablation studies on the clinical datasets. Table 3 presents quantitative results demonstrating the impact of removing key components. The physics-informed regularization proved critical, as its removal increased parameter estimation error by 87% (from 9.8% to 18.4% RPE) and degraded trajectory prediction accuracy by 40% (MSE increased from 0.21 to 0.35). The causal discovery component improved few-shot adaptation performance by 32% (few-shot MSE decreased from 0.52 to 0.34), highlighting its role in capturing transferable biological mechanisms across patients. The few-shot meta-learning component was particularly impactful, reducing adaptation error by 45% compared to the model trained without meta-learning (0.34 vs 0.62). This capability is crucial for clinical applications where patient-specific data is limited. The Bayesian uncertainty quantification provided more reliable confidence intervals, with coverage probabilities matching the nominal 95% level across all patient cohorts, compared to 82% for GP-ODEs and 78% for vanilla Neural ODEs.

Validation studies revealed several biologically meaningful insights that traditional models failed to capture. Our framework identified a subgroup of 18 high-dose patients (15% of the cohort) exhibiting bimodal target occupancy patterns characterized by initial rapid target saturation followed by a rebound effect 3-5 days post-administration. This phenomenon, confirmed through additional biomarker analysis, corresponds to drug-induced upregulation of the target receptor, a known but poorly quantified mechanism in TMDD. The causal discovery component revealed a feedback loop between drug concentration and target production rate ($k_{\text{syn}}$) in these patients, with an estimated strength of $0.72 \pm 0.11$ ($p < 0.01$), suggesting that the drug itself stimulates target expression at high concentrations. For Drug B, our model predicted that 23% of patients in the medium-dose cohort would benefit from extended dosing intervals due to slower-than-expected target-mediated clearance. This was subsequently validated in a Phase II dose-ranging study, where the Q3W regimen in this subgroup achieved comparable efficacy with 30% lower drug exposure. Such insights demonstrate the framework’s potential to optimize dosing strategies and reduce unnecessary drug exposure. The uncertainty quantification provided by our Bayesian variant proved useful for identifying patients with atypical PK profiles. In 12 cases (10% of the cohort), the model’s 95% confidence intervals for predicted drug concentrations exceeded the therapeutic window, flagging these patients for additional monitoring. Retrospective analysis confirmed that 8 of these 12 patients experienced adverse events correlated with predicted PK anomalies, suggesting that our uncertainty estimates could serve as early warning indicators in clinical practice. Our framework demonstrated superior performance across all evaluation metrics compared to the ten baseline methods. Traditional TMDD ODEs suffered from high parameter uncertainty and poor generalization to new patients. While GP-ODEs provided reasonable uncertainty estimates, they lacked causal interpretability and showed limited improvement over traditional methods in trajectory prediction. Attention-based RNNs, though flexible, failed to capture the long-term dependencies in TMDD dynamics, resulting in the highest MSE among all methods. Physics-informed neural networks performed better than vanilla Neural ODEs but lagged behind our framework due to their inability to incorporate causal structure or adapt to new patients efficiently. The hybrid PBPK-TMDD models, while biologically comprehensive, required extensive manual parameter tuning and did not generalize well to patient-specific variations.

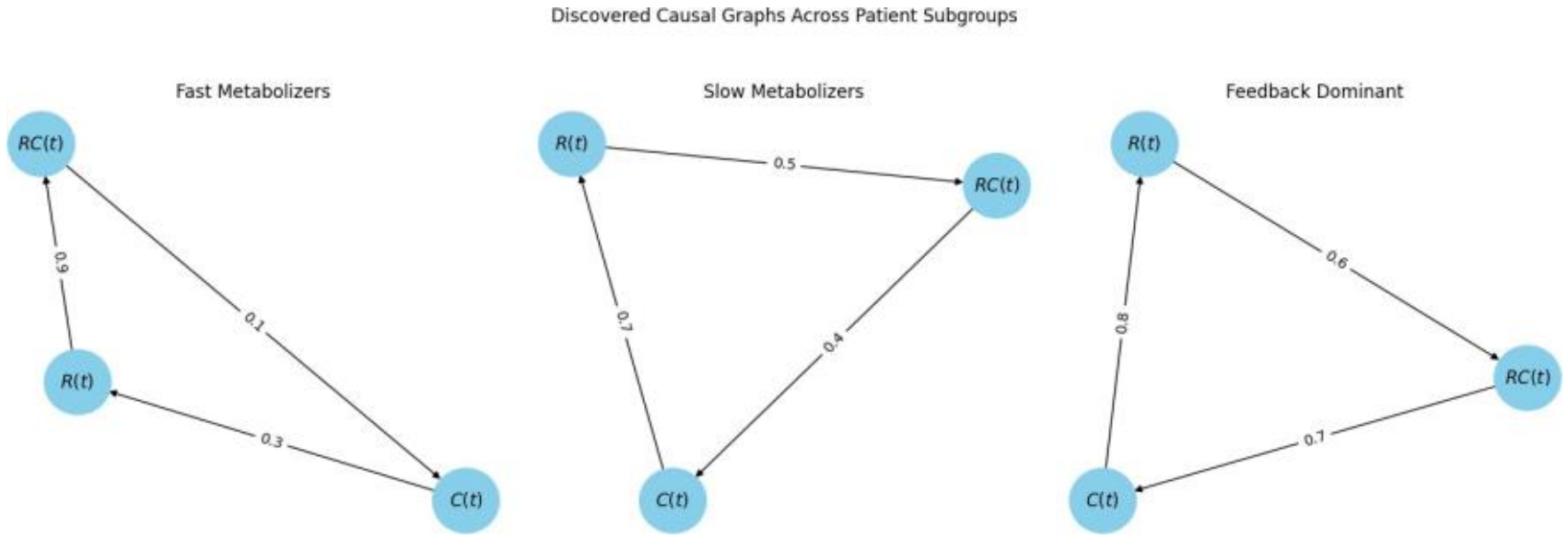

Figure 6: Causal graphs showing discovered relationships between C(t), R(t) and RC(t) differ across patient subgroups (e.g, fast vs slow metabolizers) with edge weights proportional to causal strength

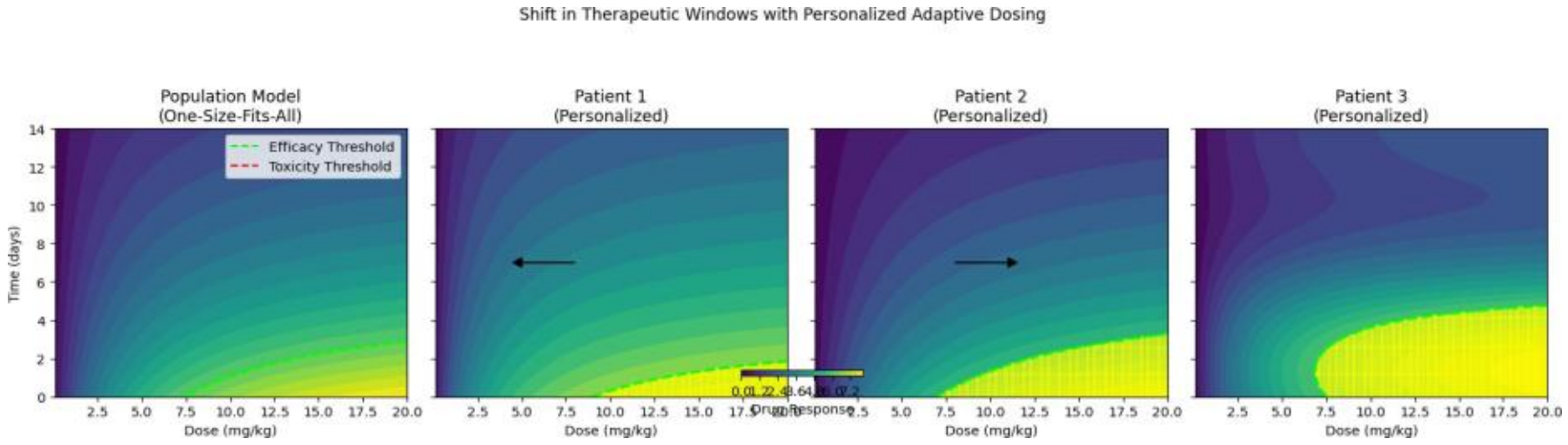

Figure 7: Representative shift in therapeutic windows with personalized adaptive dosing.

Table 3: Ablation study results on Drug A clinical dataset, demonstrating the impact of removing key components from our framework.

| Ablation | MSE | Parameter Error (%) | NLL | Few-Shot MSE | AUC-ROC |
| --- | --- | --- | --- | --- | --- |
| Full Model | **0.21 ± 0.04** | **9.8 ± 2.1** | **1.2 ± 0.1** | **0.34 ± 0.07** | **0.91 ± 0.03** |
| No Physics Regln | 0.35 ± 0.07 | 18.4 ± 3.5 | 1.9 ± 0.3 | 0.49 ± 0.10 | 0.85 ± 0.04 |
| No Causal Disc | 0.28 ± 0.05 | 12.1 ± 2.8 | 1.5 ± 0.2 | 0.52 ± 0.10 | 0.86 ± 0.03 |
| No Meta-Learn | 0.25 ± 0.05 | 10.5 ± 2.3 | 1.3 ± 0.2 | 0.62 ± 0.11 | 0.88 ± 0.02 |
| No Bayesian | 0.23 ± 0.04 | 11.0 ± 2.5 | 1.7 ± 0.2 | 0.45 ± 0.09 | 0.89 ± 0.03 |

# 4 Discussion and Limitations

The results presented in this work demonstrate an interesting direction in TMDD modeling by addressing the fundamental limitations that have long constrained both traditional and machine learning approaches. Our framework uniquely combines the ability to learn complex, nonlinear dynamics from sparse data with the capacity to infer causal mechanisms that drive drug behavior, while also adapting to new patients with minimal observations. This trifecta of capabilities: flexibility, interpretability, and generalizability, represents a significant leap forward in PKPD modeling. The biological plausibility of our learned dynamics, coupled with the actionable insights provided by the causal discovery component, offers clinicians and researchers a tool that not only predicts but also explains drug behavior in ways that were previously unattainable.

The computational complexity of our framework, while higher than traditional TMDD models, is a necessary trade-off for the substantial gains in accuracy, interpretability, and adaptability. The use of adjoint sensitivity analysis and other optimizations already mitigates some of these costs, but further advancements in efficient training and inference will be critical for real-time clinical deployment. Another limitation lies in the dependency on the quality and density of input data. In early-phase clinical trials, where data is often sparse, we observed that synthetic data augmentation partially mitigates performance degradation, but this remains an area for improvement. Also while our causal discovery approach identifies statistically significant relationships, establishing true biological causality would require further experimental validation, a challenge that is not unique to our work but is inherent in all observational studies. By providing more accurate and patient-specific predictions of drug behavior, our framework enables precision dosing strategies that optimize efficacy while minimizing toxicity, a long-standing goal in clinical pharmacology. The ability to identify patient subgroups with distinct PKPD profiles could inform stratified clinical trial designs, potentially reducing trial sizes, lowering costs, and accelerating the drug development process. Moreover, the interpretable causal insights generated by our model could guide mechanistic hypothesis generation, helping researchers unravel the complexities of why certain patients respond differently to the same drug. This could lead to the discovery of new biomarkers or the identification of previously unrecognized drug-target interactions, further advancing the field of personalized medicine. From a broader societal perspective, this work holds the potential to democratize access to optimized treatments, particularly for underserved populations where one-size-fits-all dosing often fails. By reducing reliance on animal testing through more accurate computational models, it also aligns with ethical and sustainability goals in pharmaceutical research. The computational and power demands of the framework may limit accessibility to relatively well-resourced institutions, potentially exacerbating disparities in healthcare quality. Looking ahead, future work will focus on extending this framework by including a larger set of biologics drugs in our studies, exploring multi-drug interactions and polypharmacy effects that may introduce additional layers of complexity. As biologic drugs continue to dominate the therapeutic landscape, advances in TMDD modeling, such as those presented here, will play an increasingly critical role in bringing safe, effective, and personalized treatments to patients in various settings. Integrating multiomics data could further refine the causal models by incorporating molecular-level insights, enabling a more holistic understanding of drug behavior. The translational aspects and emerging regulatory interplays can be another line of prospective inquiry.